\documentclass[11pt]{article}

\usepackage[final]{acl}
\usepackage{times}
\usepackage{latexsym}
\usepackage[T1]{fontenc}
\usepackage[utf8]{inputenc}
\usepackage{microtype}
\usepackage{inconsolata}
\usepackage{graphicx}
\usepackage{amsmath,amssymb}
\usepackage{booktabs}
\usepackage{capt-of}
\usepackage{multirow}

\title{Scrambling Is Not Role Reversal: Karaka-Typed Pregroup Representations\\ of Hindi Word Order in Classical and Quantum Models}

\author{
  Gautami Sanjay Naik\textsuperscript{1,2}\thanks{Corresponding author: \texttt{gautaminaik2000@gmail.com}},
  Ashwanth Krishnan\textsuperscript{2},
  Krishna Bhatia\textsuperscript{3},
  Aswath Babu\textsuperscript{1} \\
  \textsuperscript{1}Indian Institute of Information Technology Dharwad, India \\
  \textsuperscript{2}QpiAI India Pvt.\ Ltd., India \\
  \textsuperscript{3}Fractal AI, India
}

\begin{document}
\maketitle

\begin{abstract}
In Hindi, \textit{raam-ne siitaa-ko kitaab dii} and \textit{kitaab siitaa-ko raam-ne dii} describe the same giving event, because the case markers, not word order, say who gave what to whom. Swap the markers on the two names and the event changes. A good representation of Hindi should respect both facts. We build a small benchmark around this idea: two constructions (an ergative transitive with a time adverb, ERG2, and a dative ditransitive, DAT), four lexical groups each, and five versions of every sentence, namely a reference order, three licensed scrambles and one role-reversed control. Each derivation is checked by machine in a karaka-typed pregroup grammar with precyclic moves. A case-aware tensor model passes all 48 group--seed cells, though its invariance to scrambling holds by construction. More tellingly, a plain bag of case-marked noun phrases passes every cell as well, provided each marker is bound to its noun; an additive bag and an untrained recurrent encoder fail. We also compile the derivations into quantum circuits. With random parameters they reproduce the invariance exactly, so we use them to ask a practical question instead: how many measurement shots does it take to see the role change? Most cells need no more than 512. The hardest one, by our estimate, would need around 70{,}000 to reach the detection threshold we set.
\end{abstract}

\section{Introduction}

Word order in Hindi is flexible. The karaka relations of a clause are signalled by postpositions such as ergative \textit{ne} and dative \textit{ko}, and as long as these stay attached to the right nouns, the nouns can often be moved around without changing who did what to whom. This kind of grammar-licensed scrambling has to be kept apart from role reversal, where the same words describe a different event. \citet{debnath2019} showed that Hindi word-order alternation can be handled in a pregroup grammar with restricted precyclic moves, so that the grammar allows the attested orders without allowing every permutation. Our question follows on from theirs. If sentence representations are built from such a grammar, do they stay the same under licensed scrambling and change under role reversal?

Pregroup grammar \citep{lambek1999} underlies the categorical compositional distributional model of meaning \citep{coecke2010,grefenstette2011} and, through it, much of quantum natural language processing (QNLP), where a grammatical reduction becomes a tensor contraction or a quantum circuit \citep{meichanetzidis2021,kartsaklis2021,lorenz2023}. QNLP has already been tried on Hindi \citep{srivastava2023,naik2026b,naik2026a}. In that work, however, word order is held fixed, so it does not tell us whether a model can tell scrambling apart from role reversal.

To test this directly we built a controlled benchmark. Each lexical group has a reference sentence, three licensed scrambles and one role-reversed control. There are two constructions. In ERG2, an ergative transitive with a time adverb, the control swaps Agent and Patient. In DAT, a ditransitive, it swaps Agent and Recipient and leaves the Theme alone. The case markers are typed words in the derivation, and each one is reduced against its noun before the precyclic analysis of the clause.

We compare a case-aware tensor model with three simpler models. One is an untrained Elman-style recurrent encoder \citep{elman1990}. The other two ignore order entirely and simply collect case-marked noun phrases: one adds noun and marker vectors, the other binds each marker to its noun. We then compile the same derivations into quantum circuits and compare their output states, first exactly and then with a limited number of measurement shots.

Two results shape the rest of the paper. First, the criterion is easy to meet on this data. The pregroup model meets it, but so does the bag that binds markers to nouns, which means the classical pass rate cannot show that pregroup structure is needed. The grammar earns its keep in a different place, by deciding which orders are licensed in the first place. Second, untrained circuits inherit the exact invariance, but how strongly they react to a role reversal depends on the random parameters. For that reason we read the quantum experiments as a measure of cost rather than as extra evidence. We make no claim of quantum advantage.

\section{Related Work}

\subsection{Pregroups, precyclicity and free word order}
Pregroup contractions such as $p\,p^r \to 1$ and $p^l\,p \to 1$ only apply to neighbouring types, so a plain pregroup derivation depends on word order \citep{lambek1999}. Freer orders have been handled by loosening this in controlled ways: \citet{lambek2000} for German, \citet{casadio2011} with cyclic metarules for several European languages, \citet{sadrzadeh2011} for focus-driven reordering in Hungarian, and \citet{casadio2014} with precyclicity for Sanskrit, which is the closest precedent for our setting. \citet{preller2007} showed that meaning attaches to the derivation, not just to the fact that a reduction exists. This is relevant here, since we want to know whether two orders of a sentence give the same morphism.

For Hindi specifically, \citet{debnath2019} type karaka and sambandh markers as $\kappa_i$, let each case-marked noun phrase reduce internally before the clause-level derivation, and pair precyclicity with three restriction mechanisms so that the grammar captures Hindi's restricted alternation without overgenerating. A fuller account appeared later \citep{debnath2023}. Neither paper evaluates a model; the aim there is derivability. From a different angle, \citet{ambati2018} found that roughly a fifth of the sentences in a Hindi treebank have non-projective dependencies, and that removing crossed composition from their CCG costs about ten points of coverage. Scrambling is common in real Hindi text, in other words, not a curiosity.

\subsection{QNLP, and QNLP for Hindi}
QNLP started as a theoretical proposal \citep{zeng2016} and has since been run at small scale in simulation and on hardware \citep{meichanetzidis2021,meichanetzidis2023,lorenz2023}, mostly with the lambeq and DisCoPy libraries \citep{kartsaklis2021}. Hindi has had some attention already. \citet{srivastava2023} built pregroup-based sentence classifiers, \citet{naik2026a} a grammar-sensitive sentiment pipeline, and \citet{naik2026b} an automatic pregroup supertagger. We do not claim to be the first to apply QNLP to Hindi. None of these papers varies word order, though, and the supertagging paper says explicitly that it leaves scrambling for later. The nearest quantum study is on Arabic, where \citet{mohammed2026} builds pregroup circuits for SVO, VSO and nominal sentences and shows that the orders can be distinguished. That is discrimination between orders, the opposite of the invariance we look for. \citet{yeung2021} point out that pregroups handle permutation-inducing rules awkwardly and cite this as one reason for moving to CCG.

\subsection{Does word order matter to neural models?}
A cluster of 2021 papers found that transformers lose surprisingly little accuracy when the input words are shuffled \citep{pham2021,sinha2021a,sinha2021b,hessel2021}. \citet{abdou2022} traced much of this to the experimental setup. The text had been shuffled before subword tokenization, which left some order information in place, and position embeddings learned from shuffled text still picked up structure. \citet{papadimitriou2022} showed that order matters mainly in sentences whose meaning cannot be guessed from the words alone. Standard benchmarks, then, are poor at revealing whether a model uses order, and controlled minimal pairs are a better tool. Our design borrows the paired invariance and directional tests of CheckList \citep{ribeiro2020} and the over-sensitivity/over-stability distinction of \citet{niu2018}.

\section{Hindi Grammatical Framework}
\subsection{Karaka pregroup derivations}
We follow the pregroup analysis of Hindi in \citet{debnath2019}. The basic types $n,o,p,s$ stand for the Agent, the object or Theme, an oblique or Recipient constituent, and the sentence. A verb takes the right adjoints of its argument types followed by $s$, so a ditransitive is $o^r p^r n^r s$. Karaka markers get types of their own, $\kappa_i$, numbered as in the Paninian inventory used by \citet{bharati1993} and \citet{begum2008}. Here $\kappa_1$ is the karta (agent), marked by ergative \textit{ne}, and $\kappa_4$ is the sampradaan (recipient), marked by dative \textit{ko}. Each case-marked noun phrase is reduced first, noun against marker, and only then does the clause-level derivation start.

Our implementation does this with the same adjacency rule that handles argument--verb contraction, $x^{(k)}\,x^{(k+1)} \to 1$, where $k$ is the adjoint level ($-1$ for a left adjoint, $0$ for a basic type, $1$ for a right adjoint). An argument meets its verb hook at levels $(0,1)$, as in $n\,n^r \to 1$. The karaka step is the same rule one level down. \textit{raam} has type $n\,\kappa_1^{l}$ and \textit{ne} has type $\kappa_1$, so \textit{raam-ne} reduces as $n\,\kappa_1^{l}\,\kappa_1 \to n$, a contraction at levels $(-1,0)$. A single engine therefore checks both the marker layer and the argument layer.

\begin{figure*}[t]
\centering
\includegraphics[width=0.85\textwidth]{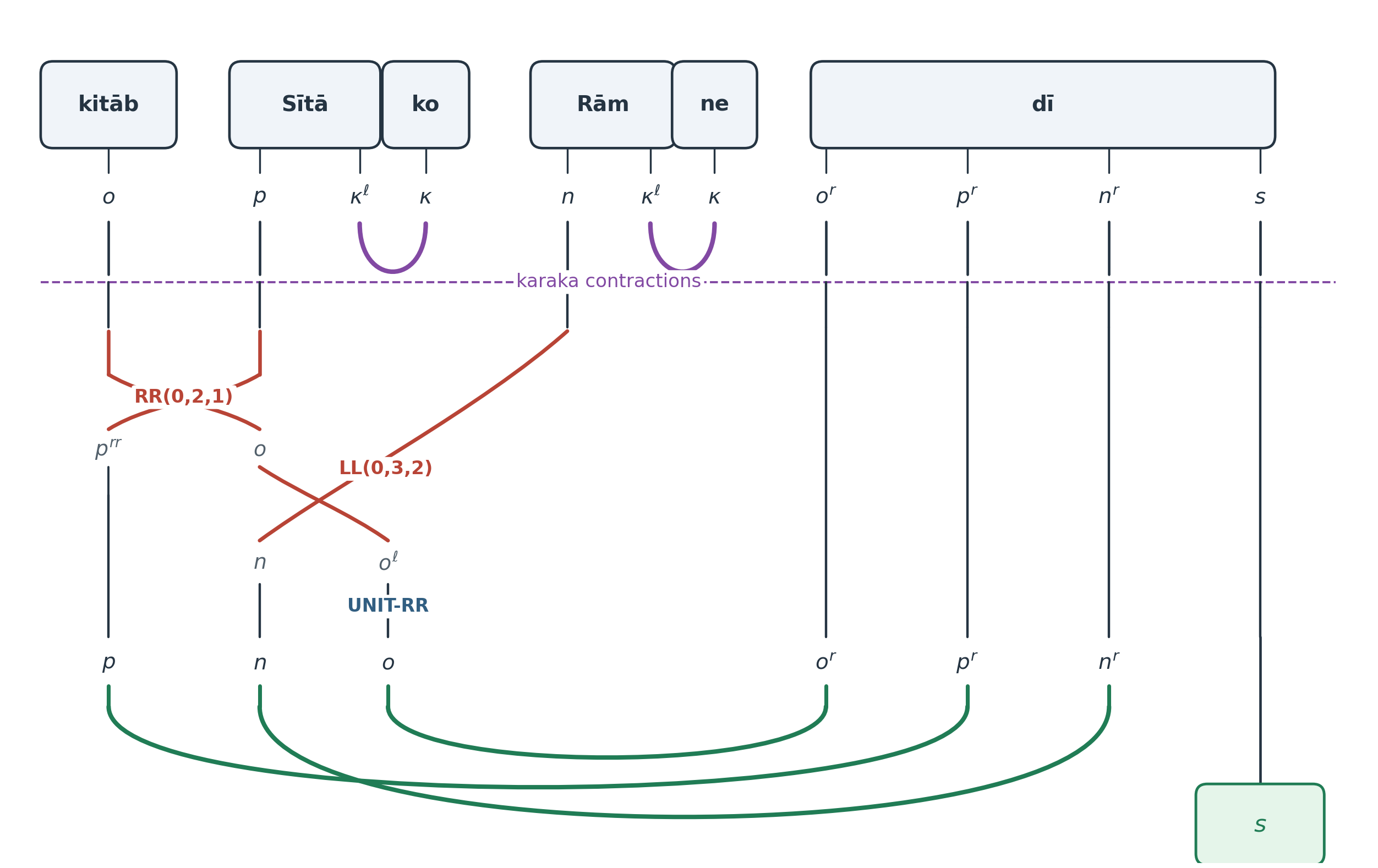}
\caption{Derivation of DAT-1, condition V3, \textit{kitaab siitaa-ko raam-ne dii}, a licensed scramble of \textit{raam-ne siitaa-ko kitaab dii}. The top half shows the unreduced sentence with \textit{ne} and \textit{ko} as separate typed wires; the purple cups are the karaka contractions, and the leftover types are listed at the dashed line. The bottom half is the precyclic derivation, which uses one RR move, one LL move and a UNIT-RR step to reach $s$. None of it is drawn by hand: every cup and crossing comes from \texttt{find\_licensing\_move()}, the same function that drives the circuit builder (\S\ref{sec:quantum-setup}).}
\label{fig:pregroup-derivation}
\end{figure*}

For reorderings beyond simple adjacency we use precyclicity \citep{casadio2011,casadio2014}, which provides two block-transposition moves. We call them LL and RR, after the (ll)- and (rr)-transformations in \citet{debnath2019}. Each rewrites a bracketed block of the type string through a double adjoint of one of its members, which makes $p^r q$ and $q p^l$ derivable from each other. A move is only available where that rewrite goes through, so arbitrary permutations are not derivable. As in \citet{debnath2019}, karaka-marked constituents sit in a subset of types that cannot be transformed, which means scrambling can move arguments around but can never detach a marker. This restriction, along with a constituent-profile check that every block move has to pass, is backed by regression tests: known ungrammatical orders must fail to derive, and the worked examples of \citet{debnath2019} must go through.

\subsection{ERG2 and DAT constructions}
ERG2 and DAT are our own names for the two construction families. \textbf{ERG2} is a transitive clause with a \textit{ne}-marked Agent, a Patient and a time adverb such as \textit{kal} (`yesterday'). The ergative marking is conditioned by perfective aspect, as in the usual Indo-Aryan split-ergative pattern \citep{dehoop2005}. \textbf{DAT} is a ditransitive with a \textit{ne}-marked Agent, a \textit{ko}-marked Recipient (karaka k4) and an unmarked Theme. Here \textit{ko} marks the recipient, as opposed to its use as a differential object marker on animate or specific objects \citep{dehoop2005,begum2008}. \citet{debnath2019} already work through one sentence with this Agent--Recipient--Theme typing. We extend it to four lexical groups with five conditions each, all verified by machine.

The five conditions are a Reference order, three variants (V1--V3) that reorder the arguments before the verb, and a Control in which two roles trade places (Agent and Patient in ERG2, Agent and Recipient in DAT). The variants have to stay grammatically licensed and keep the Reference's assignment of roles. The Control is also grammatical, but its role assignment is changed on purpose. With eight groups, the benchmark has 40 sentences in all.

\section{Experimental Design}
\subsection{Evaluation criterion}
All models are scored with the same test, which we call \texttt{ROLE\_GT\_ALL\_INV}. A model passes if the Control is farther from the Reference than every variant is:
\begin{equation*}
d(R,C) > \max_{i\in\{1,2,3\}} d(R,V_i).
\end{equation*}
For Bag-add, all five representations are analytically identical. We therefore report these cases as ties (failures), including the three apparent passes caused solely by floating-point rounding at approximately $10^{-16}$ (Table~\ref{tab:classical}); all other pass counts use the strict comparison above.
We also report a signed margin, $\text{RSS} = d(R,C) - \tfrac13\sum_i d(R,V_i)$. The idea is the same as CheckList's pairing of invariance and directional tests \citep{ribeiro2020}: one change that should not matter and one that should are checked side by side.

Part of this test is uninformative for some models. A representation that never looks at word order will pass the invariance half automatically, and that tells us nothing. The situation resembles the argument for control tasks in probing \citep{hewitt2019}: a result is only meaningful next to a baseline that could have failed. Accordingly, we treat role sensitivity, and the comparison with models that can fail, as the part that carries evidence.

\subsection{Case-aware representation}
\label{sec:case-aware}
The case-aware model computes a fixed multilinear function of vectors attached to roles; it never sees the tokens in sequence. Every vector is in $\mathbb{R}^4$ and is drawn once per lexical group and seed from a deterministic random stream keyed by token. The six seeds give six independent parameter draws. They are not extra sentences.

In \textbf{ERG2}, let $a$ and $p$ be unit-length Agent and Patient vectors, $V\in\mathbb{R}^{4\times4\times4}$ a verb tensor and $M\in\mathbb{R}^{4\times4}$ an operator for the time adverb. The arguments are contracted into the verb as $V(p,a)_s = \sum_{o,n} V_{o,n,s}\,p_o\,a_n$. For the Reference and V1 the sentence vector is $h = M\,V(p,a)$. For V2 and V3, $M$ is first folded into the verb, $V'_{o,n,t} = \sum_s M_{t,s}V_{o,n,s}$, giving $h = V'(p,a)$. This is the same trilinear form summed in another order, so $h_R=h_{V1}=h_{V2}=h_{V3}$ up to rounding error. The Control puts each argument in the other's slot, $h_C = M\,V(a,p)$.

In \textbf{DAT}, with unit-length Agent $a$, Recipient $r$ and Theme $t$ and an order-4 verb tensor $V_{\text{dat}}$, the Reference and all three variants give $h_s = \sum_{o,p,n}(V_{\text{dat}})_{o,p,n,s}\,t_o\,r_p\,a_n$. The Control swaps Agent and Recipient, $h_C = V_{\text{dat}}(t,a,r)$.

Distances between these vectors are cosine distances, $d(u,v) = 1 - \frac{u\cdot v}{\lVert u\rVert\lVert v\rVert}$. In our result files $|d(R,V_i)|$ never exceeds $2.2\times10^{-16}$, so the case-aware model passes whenever $d(R,C) > 0$.

\subsection{Comparison models}
The comparison models reuse the case-aware model's seeded vectors for nouns, verbs, adverbs and markers. Only the way they are combined is different.

\textbf{Sequential encoder.} This is an untrained Elman-style recurrent network \citep{elman1990}, $h_i = \tanh(A h_{i-1} + B x_i)$, with random $A$ and $B$. It reads every token, \textit{ne} and \textit{ko} included, in surface order. (Elman's network used a logistic unit; we use $\tanh$.) Because it depends on order, it can fail on both the invariance and the role side.

\textbf{Bags of case-marked NPs.} Both bag models sum over phrases and so give the same result for any reordering. \emph{Bag-add} simply adds noun and marker vectors. \emph{Bag-bind} first multiplies each marker into its noun elementwise, $\sum_{\text{NP}} x_{\text{noun}}\odot x_{\text{marker}}$, and then adds any unmarked words.

\subsection{Quantum realization and finite-shot evaluation}
\label{sec:quantum-setup}
Each licensed derivation from \S3 becomes a circuit. Every atomic wire gets one qubit; tokens are encoded by $(R_z,R_y,R_z)$ rotations keyed to the token; the verb is a four-wire register entangled with CZ gates; contractions become cups; and each precyclic LL or RR move becomes a SWAP. A SWAP is only placed where the engine's licensing check accepts the move, with no generic reordering step. The parameters are random and are not trained. We compare two output states by their fidelity $F(\psi,\varphi) = |\langle\psi|\varphi\rangle|^2$ \citep{nielsen2010} and write $D = 1-F$ for the fidelity distance. Lowercase $d$ is kept for the classical cosine distance.

Real hardware only gives measurement counts, so we also simulate finite sampling. The SWAP test \citep{buhrman2001} would need an ancilla and both states at the same time. We instead run one condition's preparation circuit, then the inverse of the other's, and estimate $F$ as the fraction of all-zeros outcomes (a compute--uncompute estimator). Its standard error shrinks as $1/\sqrt{N_{\text{shots}}}$. We try 512, 1024 and 4096 shots, which is below the 8192 used in earlier QNLP hardware runs \citep{lorenz2023}, and repeat each measurement 20 times, with separate seeds for the circuit parameters and for sampling.

\section{Classical Model Evaluation}

\begin{table}[t]
\centering
\small
\setlength{\tabcolsep}{4pt}
\resizebox{\columnwidth}{!}{%
\begin{tabular}{llcc}
\toprule
 & Model & Pass & RSS mean (median; range) \\
\midrule
\multirow{4}{*}{\rotatebox{90}{ERG2}}
 & Case-aware & 24/24 & 0.747 (0.496; 0.036, 1.897) \\
 & Bag-bind   & 24/24 & 0.129 (0.063; 0.007, 0.497) \\
 & Bag-add    & 0/24$^\dagger$ & 0.000 \\
 & Seq.\ RNN  & 2/24 & $-$0.065 ($-$0.052; $-$0.560, 1.074) \\
\midrule
\multirow{4}{*}{\rotatebox{90}{DAT}}
 & Case-aware & 24/24 & 0.816 (0.829; 0.048, 1.556) \\
 & Bag-bind   & 24/24 & 0.320 (0.228; 0.012, 1.102) \\
 & Bag-add    & 0/24$^\dagger$ & 0.000 \\
 & Seq.\ RNN  & 0/24 & $-$0.187 ($-$0.095; $-$1.085, $-$0.003) \\
\bottomrule
\end{tabular}}
\caption{Classical \texttt{ROLE\_GT\_ALL\_INV} pass counts over 4 groups $\times$ 6 seeds, and RSS. $^\dagger$Bag-add gives identical vectors for all five conditions, so $d(R,C)=0$ exactly; at floating-point precision 1 ERG2 and 2 DAT cells pass on rounding noise ($\sim\!10^{-16}$), which we count as failures.}
\label{tab:classical}
\end{table}

Table~\ref{tab:classical} summarises the classical results. The case-aware model passes in all 48 cells. As \S\ref{sec:case-aware} shows, its invariance is exact by construction and a pass only needs $d(R,C)>0$, so a significance test would add nothing.

The bag models are more revealing. Bag-add fails throughout. Once nouns and markers are added up, the Reference and the Control contain the same vectors, and the role change disappears. Bag-bind, in contrast, passes all 48 cells, with smaller margins than the case-aware model but never negative ones. On this data, it seems, any order-free model that keeps each marker attached to its own noun will pass; the karaka markers carry all the information the criterion needs. So the pass rate gives no reason to prefer the pregroup model over Bag-bind. The grammar matters for a different reason. A bag gives every reordering of its phrases the same vector, ungrammatical ones included, and would call all of them invariant. The pregroup engine refuses to derive those orders (\S3.1), and its derivations can also be compiled straight into circuits (\S\ref{sec:quantum-setup}).

The untrained recurrent encoder passes 2 of 24 ERG2 cells (ERG2-4 with seed 45 and ERG2-1 with seed 47) and none of the DAT cells. Its mean RSS is negative in both constructions: it usually puts the scrambled variants farther from the Reference than the role-reversed Control. The 24 cells in each construction are four lexical groups under six seeds, so they are not independent, and we do not run a cell-level significance test. Looking at groups instead, no group passes under more than one of its six seeds. This describes one untrained encoder and should not be read as a claim about trained recurrent models.

\section{Quantum Circuit Evaluation}
We see this part of the study as a feasibility check and a measurement-cost estimate, not as a second source of evidence about roles. The circuits implement the same derivations as the tensor model, so their invariance is again built in. And since the parameters are random, the size of the gap between Reference and Control depends on the draw, not on the grammar. What the circuits can show is how expensive it is to detect that gap by sampling.

\begin{table*}[t]
\centering
\small
\begin{minipage}[t]{0.40\textwidth}
\centering
\footnotesize
\setlength{\tabcolsep}{3pt}
\resizebox{\linewidth}{!}{%
\begin{tabular}{lcc}
\toprule
 & $F(R,C)$ mean & \\
 & (median; range) & Pass \\
\midrule
ERG2 & 0.819 (0.922; 0.088, 0.999986) & 24/24 \\
DAT  & 0.760 (0.866; 0.011, 0.99973) & 24/24 \\
\bottomrule
\end{tabular}}
\caption{Exact Reference--Control fidelity and \texttt{Q\_ROLE\_GT\_ALL\_INV\_FID} pass counts. The upper range is given to enough digits to show $F(R,C)<1$.}
\label{tab:qfid}
\end{minipage}\hfill
\begin{minipage}[t]{0.57\textwidth}
\centering
\footnotesize
\setlength{\tabcolsep}{4pt}
\resizebox{\linewidth}{!}{%
\begin{tabular}{lccc}
\toprule
 & 512 shots & 1024 shots & 4096 shots \\
\midrule
ERG2 replicates & 441/480 (91.9\%) & 444/480 (92.5\%) & 452/480 (94.2\%) \\
ERG2 fully passing & 22/24 & 22/24 & 22/24 \\
DAT replicates & 460/480 (95.8\%) & 467/480 (97.3\%) & 473/480 (98.5\%) \\
DAT fully passing & 21/24 & 23/24 & 23/24 \\
\bottomrule
\end{tabular}}
\caption{Finite-shot \texttt{Q\_ROLE\_GT\_ALL\_INV\_SHOT}. \emph{Replicates}: passing replicates out of 480. \emph{Fully passing}: cells that pass all 20 replicates.}
\label{tab:qshot}
\end{minipage}
\end{table*}

\subsection{Exact fidelity}
All scrambled variants reproduce the Reference state to floating-point precision, with $|1-F(R,V_i)| \le 8.9\times10^{-16}$ in all 48 cells. Every Control has $F(R,C) < 1$, so both constructions pass 24/24 (Table~\ref{tab:qfid}). The margins, though, vary a lot. $F(R,C)$ runs from 0.088 to 0.999986 in ERG2 and from 0.011 to 0.99973 in DAT, and the smallest gap, ERG2-1 with seed 42, is only $D(R,C) = 1.43\times10^{-5}$. With untrained parameters the circuit is guaranteed to be invariant, but it is not guaranteed to react strongly to a role change; a particular draw can make the change almost invisible. Controlling this would take training, which we did not do.

\subsection{Finite-shot robustness}
Table~\ref{tab:qshot} gives, for each budget, the number of passing replicates and the number of cells that pass all 20. More shots help, as expected. Since the licensed scrambles have fidelity exactly 1 with the Reference, all of the uncertainty comes from sampling the Control. If $F(R,C)=1-\epsilon$, the chance of seeing at least one outcome that separates the two after $N$ shots is $1-(1-\epsilon)^N$, so a very small $\epsilon$ can require a very large budget. DAT-1 (seed 44) and DAT-3 (seed 47) pass 19 of 20 replicates at 512 shots and all 20 from 1024 on. Three cells still fall short at 4096 shots: ERG2-1 with seed 42 passes none of its replicates at any budget, ERG2-4 with seed 46 passes 1, 4 and 12 of 20, and DAT-3 with seed 45 passes 2, 7 and 13 of 20. We report the budgets we actually ran and did not raise them until everything passed \citep{card2020}.

\section{Finite-Shot Analysis}
\subsection{Estimator validation}
Before using the estimator we tried it on three pairs of states with known fidelity: identical states ($F=1$), orthogonal states ($F=0$) and a pair with $F=0.5$. The first two gave the expected boundary values. For the third, the estimates were 0.512, 0.479, 0.505 and 0.500 at 512, 1024, 4096 and 100{,}000 shots, all within $3\sigma$ of the true value. When a gap goes undetected below, then, the cause is the size of the gap and not the estimator.

\subsection{Signal-to-noise classification}
For every cell we divide $D_{\text{role}} = D(R,C)$ by the standard error of the shot noise, $SE = \sqrt{F(1-F)/N_{\text{shots}}}$. A ratio above 3 counts as \emph{robustly detectable}, 1 to 3 as \emph{marginally detectable}, and below 1 as \emph{not resolved}. The cut-offs are our own, loosely modelled on the $3\sigma$ convention in high-energy physics. ``Robustly detectable'' is used only in this sense; the replicate-based count in Table~\ref{tab:qshot} is called ``fully passing''.

\begin{figure*}[t]
\centering
\begin{minipage}[c]{0.40\textwidth}
\centering
\small
\begin{tabular}{lccc}
\toprule
Shots & Robust & Marginal & Not res. \\
\midrule
512  & 40/48 & 5/48 & 3/48 \\
1024 & 41/48 & 4/48 & 3/48 \\
4096 & 45/48 & 1/48 & 2/48 \\
\bottomrule
\end{tabular}
\captionof{table}{Signal-to-noise classes of $D_{\text{role}}/SE$ per budget. Robust: $>3$; marginal: 1--3; not resolved: $<1$.}
\label{tab:snr}
\end{minipage}\hfill
\begin{minipage}[c]{0.56\textwidth}
\centering
\includegraphics[width=\linewidth]{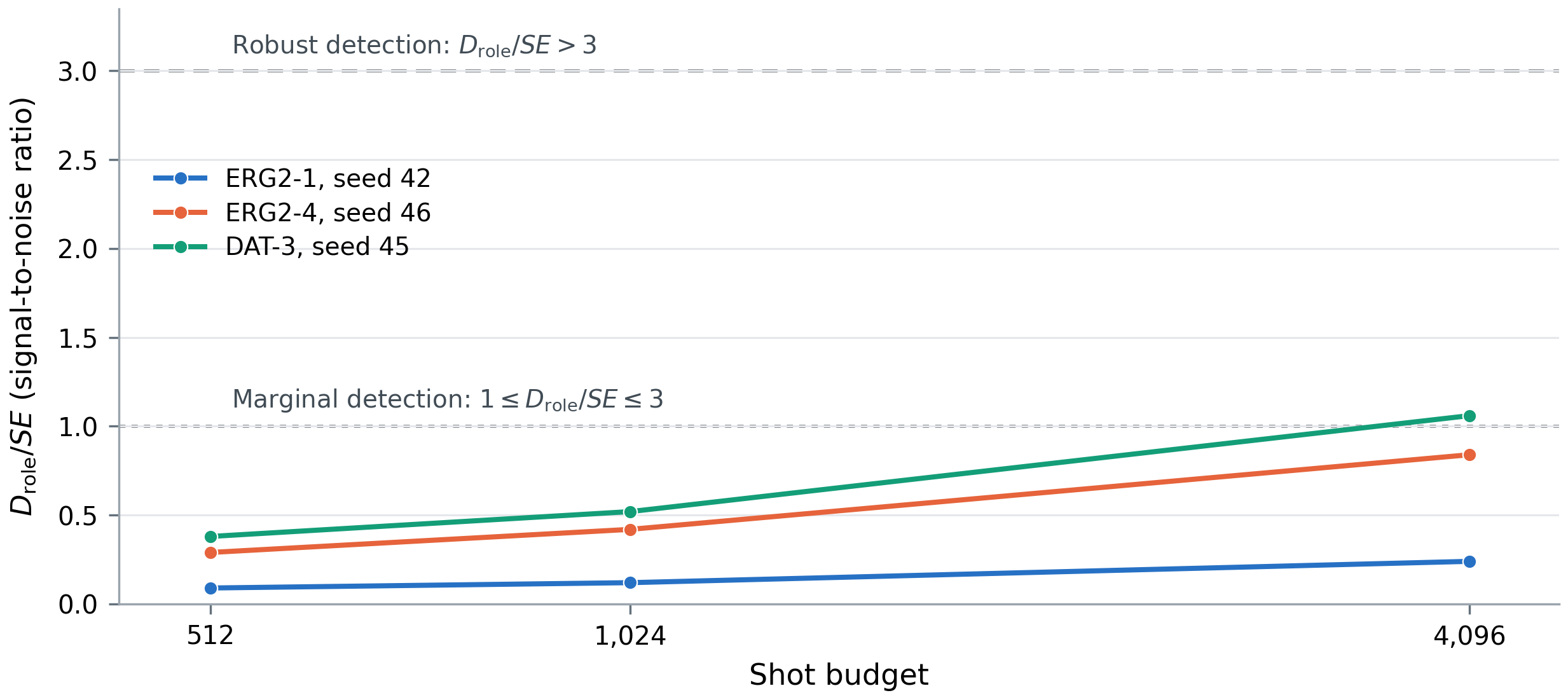}
\caption{$D_{\text{role}}/SE$ against shot budget for the three not-resolved cells. DAT-3/seed 45 reaches the marginal band at 4096 shots; ERG2-4/seed 46 approaches it (0.84); ERG2-1/seed 42 stays at 0.24, about $4\times$ below the marginal threshold. Since $D/SE$ grows as $\sqrt{N}$, that cell would need an estimated $17\times$ more shots ($\approx$70{,}000) to reach $D/SE=1$; this is an extrapolation, not a measured budget.}
\label{fig:snr-vs-shots}
\end{minipage}
\end{figure*}

Table~\ref{tab:snr} gives the counts. Every not-resolved classification belongs to one of three cells, the same three as in \S6.2 (Figure~\ref{fig:snr-vs-shots}). ERG2-1 with seed 42 ($D_{\text{role}} = 1.43\times10^{-5}$) has $D/SE$ of 0.086, 0.121 and 0.242 at the three budgets. ERG2-4 with seed 46 ($D_{\text{role}} = 1.71\times10^{-4}$) gets to 0.836 at 4096 shots. DAT-3 with seed 45 ($D_{\text{role}} = 2.72\times10^{-4}$) rises from 0.373 to 1.055 and is the single marginal cell at 4096 shots. The marginal classifications at 512 and 1024 shots (five and four of them) belong to other cells, namely ERG2-2/45, ERG2-4/44, DAT-1/44, DAT-3/47 and DAT-4/44. Each of these passes at least 19 of 20 replicates and is robust by 4096 shots. Depending on the budget, 40 to 45 of the 48 cells are robustly detectable. Going by the extrapolation for the hardest cell, the number of shots needed to see a role reversal varies by more than two orders of magnitude between random draws of the same grammar.

\section{Discussion and Conclusion}
\subsection{Discussion}
In both constructions the grammar-licensed representation is exactly invariant to licensed scrambling and responds to role reversal, and the untrained recurrent encoder does neither. Most of this, however, follows from the design, and Bag-bind does just as well on the criterion. The positive classical finding is therefore a modest one: binding each karaka marker to its noun is enough to pass. It does not show that pregroup structure is necessary. Where the grammar helps is in limiting which orders count as licensed and in giving a derivation that can be turned into a circuit.

The tensor model and the circuits agree, but they are generated by the same derivation engine, so the agreement shows that the circuit builder is implemented correctly and should not be counted as independent support. Along the way we found and fixed two bugs. One was a wire-restoration fault in the two-qubit entangling helper, which had made two roles look identical. The other was a block-transposition fault in SWAP emission that only showed up with the length-2 block move in DAT V3. Neither fix changed the ERG2 results, which had already been frozen.

ERG2-1 with seed 42 deserves a comment of its own. Its exact fidelity leaves no doubt that the Control differs from the Reference, yet $F(R,C) = 0.999986$. With random parameters, then, the strength of the role effect is essentially arbitrary. The grammar ensures that Reference and Control are computed differently, not that they end up far apart. Any practical use of such circuits would need trained or constrained parameters that keep role distances well above the level of shot noise.

\subsection{Conclusion}
We set out to see whether a grammar-based representation of Hindi could ignore licensed scrambling while still noticing role reversal. Karaka-typed pregroup derivations, checked by machine and compiled into circuits that only swap wires where the grammar allows it, do both exactly. A bag of marker-bound phrases does too, which tells us that on this benchmark case marking, not pregroup structure, decides the outcome. The quantum circuits add nothing new about roles, but they do put a price on detection: most cells are resolved within 512 shots, while the hardest would need an estimated 70{,}000 to reach our threshold. The obvious next steps are a trained or pretrained baseline, harder negative examples and broader coverage of Hindi.

\section*{Limitations}
The benchmark is small, with two constructions, eight lexical groups and 40 sentences, and the 24 cells per construction reuse four groups across six parameter seeds, so they are not independent observations. We only reorder arguments before the verb; postverbal scrambling, which is frequent in Hindi, is not covered. When we call a scramble meaning-preserving we mean that the role assignment is unchanged. Scrambling in Hindi does change information structure (topic and focus), and our representations do not model that. We have no harder negatives, such as a change to a single marker, or \textit{ko} as a differential object marker set against \textit{ko} as a dative. All models run on random, untrained parameters. We could not test a pretrained Hindi or multilingual model such as MuRIL, IndicBERT or mBERT, because the weights were not available in our compute environment; this is the comparison whose outcome is hardest to predict, and its absence is the biggest gap in the study. Every quantum result comes from simulation, with nothing run on hardware.


\end{document}